\documentclass[10pt,twocolumn,letterpaper]{article}

\usepackage[pagenumbers]{cvpr} 

\definecolor{cvprblue}{rgb}{0.21,0.49,0.74}
\usepackage[pagebackref,breaklinks,colorlinks,allcolors=cvprblue]{hyperref}
\usepackage{booktabs} \usepackage{multirow} \usepackage{graphicx}
\usepackage[table]{xcolor}
\usepackage{adjustbox}
\newcommand{\fitwidth}[1]{\adjustbox{max width=\linewidth}{#1}}
\def\confName{CVPR}
\def\confYear{2027}

\title{GeoAuto: Output-Level Geometry Supervision for Driving VLAs}

\author{%
  Feng Qiao\textsuperscript{1,2,$\dagger$} \quad
  Wei Liu\textsuperscript{1,$\ddagger$} \quad
  Mingdian Liu\textsuperscript{1} \quad
  Chongruo Wu\textsuperscript{1} \quad
  Chenxi Lin\textsuperscript{1} \quad
  Qirui Wu\textsuperscript{1} \quad
  Jinyun Zhou\textsuperscript{1} \\[0.3em]
  Yikai Wang\textsuperscript{1} \quad
  Yifeng Xiong\textsuperscript{1,3} \quad
  Nathan Jacobs\textsuperscript{2} \quad
  Jian Huang\textsuperscript{1} \quad
  Xianming Liu\textsuperscript{1} \quad
  Hang Zhang\textsuperscript{1} \\[0.5em]
  \textsuperscript{1}XPeng Motors \quad
  \textsuperscript{2}Washington University in St.~Louis \quad
  \textsuperscript{3}University of California, Irvine
}

\begin{document}
\maketitle
{\renewcommand{\thefootnote}{$\dagger$}%
 \footnotetext{Work done during an internship at XPeng Motors.}}
{\renewcommand{\thefootnote}{$\ddagger$}%
 \footnotetext{Corresponding author: \texttt{liuw1619@gmail.com}}}
\begin{abstract}

Vision-Language-Action (VLA) models bring the world knowledge of vision-language models (VLMs) to end-to-end autonomous driving, but they are pre-trained on 2D image-text alignment and encode little metric 3D structure. Existing methods provide geometry to the VLM either at the input level, as LiDAR or estimated depth, or at the feature level, as the features of a frozen 3D foundation model. However, they share two drawbacks: the VLM receives geometry instead of learning it, and the external geometry source remains in the inference loop. GeoAuto instead supervises geometry at the output level: the VLM predicts a metric point map from its own visual tokens, and an occupancy expert predicts class-agnostic occupancy and its scene flow. The targets are built offline from LiDAR and 3D boxes, and all geometry heads are removed after training, so GeoAuto remains a camera-only VLA with the inputs and latency of its base model. In our ablation studies, output-level supervision improves planning at no inference cost, whereas input- and feature-level injection fail to improve planning despite adding 37-62\% latency and nearly doubling memory usage. Moreover, output-level supervision is effective only when the target is class-agnostic and its gradients reach a fully trained vision encoder. GeoAuto achieves the best planning results among compared 
methods on nuScenes without ego status, the highest driving score on Bench2Drive, and the highest PDMS on NAVSIM.
\end{abstract}    
\section{Introduction}
\label{sec:intro}

\begin{figure*}[th]
  \centering
  \includegraphics[width=0.85\linewidth]{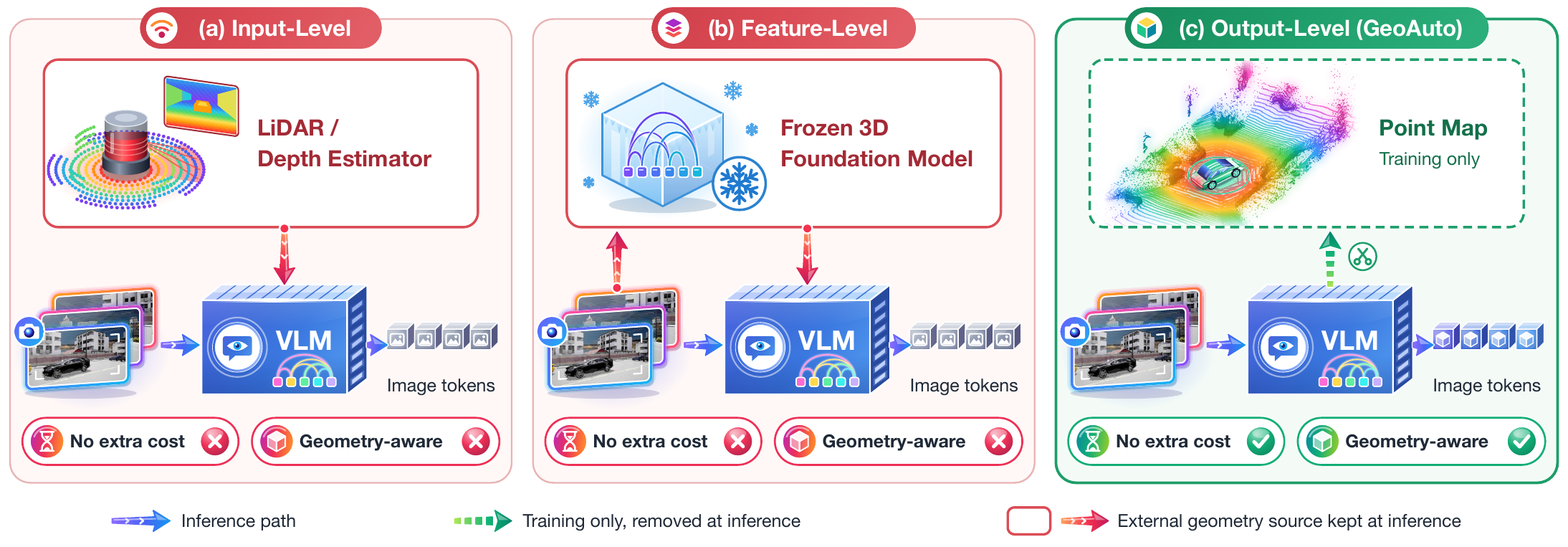}
  \caption{\textbf{Where geometry enters a driving VLA.}
  (a) Input-level methods feed LiDAR or estimated depth into the VLM.
  (b) Feature-level methods inject the features of a frozen 3D foundation model.
  Both keep an external geometry source in the inference loop, and the VLM receives geometry rather than learning it.
  (c) GeoAuto supervises geometry at the output level: during training, the VLM must predict 3D geometry (here, a per-pixel point map) from its own image tokens, which makes these tokens geometry-aware.
  The prediction heads are then removed, so GeoAuto remains camera-only.
  ``No extra cost'' refers to inference latency and memory.}
  \label{fig:teaser}
\end{figure*}

Vision-Language-Action (VLA) models have recently achieved strong results in end-to-end autonomous driving~\cite{orion,fsdrive,autovla,opendrivevla,recogdrive,unidrivevla,vlga,zhou2026qwen}. Built on pre-trained vision-language models (VLMs), they offer world knowledge, instruction following, and a language interface. Driving, however, requires an understanding of metric 3D geometry and motion: how far away the leading vehicle is, whether a pedestrian is entering the lane, and how much space remains on the left. The VLM backbones of these models are pre-trained on 2D image--text alignment, and their visual features encode little 3D structure. Depth probes recover almost no depth information from VLA visual embeddings~\cite{li2026spatial,yang2026understanding}, a 2D-tokenized LLM scores close to zero on 3D detection~\cite{bai20243d}, and a frozen VLM encoder trails a dedicated 3D detector by more than 6\,mAP, a gap that closes only when the vision tower is trained jointly~\cite{zhou2026qwen}. In short, current VLAs capture semantics well but have a limited understanding of 3D geometry.

Existing methods provide geometry to the VLM either at the input level or at the feature level. Input-level methods add 3D inputs to the model: LiDAR or BEV features~\cite{liu2026drivepi,huang2026automot}, 3D detector queries~\cite{bai20243d,opendrivevla}, or monocular depth encoded as 3D positional embeddings~\cite{li2026spacedrive,histvla}. Feature-level methods fuse, concatenate, or align the representation of a frozen geometry foundation model such as VGGT~\cite{vggt,vggtomega,dvgt2,Wang_2026_CVPR,vlga,latentwam,li2026spatial}. Both levels share two drawbacks. First, the VLM receives geometry rather than learning it: the 3D information is computed by an external module, and nothing requires the VLM's own representation to encode 3D structure. This is especially true of the vision encoder, which most of these methods keep frozen. Second, except for alignment-only variants~\cite{li2026spatial}, the external sensor or network remains in the inference loop and adds latency and memory. Each level also has its own limitations. Input-level methods that use LiDAR require an additional sensor at deployment and depend on precise LiDAR--camera calibration. Feature-level methods rely on teachers that are trained mostly on static, non-driving reconstruction data and recover geometry only up to scale~\cite{vggt,zuo2026dvgt,Wang_2026_CVPR}. Their features also lie in a separate representation space that the VLM must learn to interpret, and the reported gains are mixed: naive fusion can hurt performance~\cite{latentwam}, distillation yields marginal gains~\cite{Wang_2026_CVPR}, and a controlled study finds no significant benefit~\cite{yang2026understanding}.

In this paper, we instead supervise geometry at the output level: rather than providing 3D information to the VLM, we require it to predict 3D information from its own visual tokens (Fig.~\ref{fig:teaser}). A planner trained by imitation can learn to ignore an injected signal when the logged trajectory can be predicted from simpler cues, whereas a prediction target can only be met if the model encodes geometry in its own representation. GeoAuto attaches three lightweight heads to a driving VLA during training. A point head predicts the metric 3D position of every pixel from the hidden states of the image tokens in the language model. An occupancy head predicts a class-agnostic occupancy grid covering $\pm 51.2$\,m around the ego vehicle from a small set of occupancy queries, processed by a separate occupancy expert that attends to the image tokens of the language model. This gives the VLM an explicit volumetric representation that also covers occluded regions. A scene-flow head predicts, from the same queries, the displacement of every occupied voxel to the next frame, so that the representation encodes motion as well as structure. All targets are built offline from data that driving datasets already provide: voxelized LiDAR sweeps, rigid box motion, and per-pixel depth from LiDAR or the simulator, which we densify on nuScenes with LiDAR-verified pseudo-depth. No occupancy annotation is required, and no geometry model runs at inference. All three heads are removed after training, so GeoAuto keeps the architecture, inputs, and latency of its base model~\cite{unidrivevla}. Auxiliary perception losses are standard in modular end-to-end planners~\cite{uniad,vad}; for VLAs, however, it remains unclear which geometric targets help and where they should enter. OccVLA~\cite{occvla} took a first step in this direction by predicting semantic occupancy inside a VLM. GeoAuto differs in three respects: its targets are purely geometric and require no semantic labels, they include per-pixel metric geometry and motion, and their gradients reach a fully trained vision encoder rather than only a set of adapters.

In addition to the method, we conduct a controlled study of where and how geometry should enter a driving VLA. Each comparison changes a single variable while the backbone, data, and training schedule are kept fixed. We make three main observations. (i)~\emph{Output-level supervision outperforms input- and feature-level injection} (Sec.~\ref{sec:exp_level}). Starting from the same occupancy-supervised model, we add pixel-level geometry in three ways: as depth-based positional embeddings (input level, following SpaceDrive~\cite{li2026spacedrive}), as cross-attended VGGT features (feature level, following VGGDrive~\cite{Wang_2026_CVPR}), or as a point-map target (output level). Only the output-level variant reduces the planning error. The two injection variants slightly increase it, while adding 37--62\% latency and nearly doubling memory usage. (ii)~\emph{Class-agnostic occupancy is a better target than semantic occupancy} (Sec.~\ref{sec:exp_ablation}). Replacing our occupancy target with 18-class semantic occupancy degrades planning, which suggests that the language model already provides object categories and that what it lacks is metric structure. (iii)~\emph{The vision encoder must be trained} (Sec.~\ref{sec:exp_ablation}). With a frozen encoder, the geometry targets retain less than 60\% of their gain, consistent with the finding that depth information lost in the encoder cannot be recovered by later layers~\cite{yang2026understanding}. Finally, the learned geometry is not limited by the quality of its labels (Sec.~\ref{sec:exp_geom}): the point maps of our planning model are more accurate than those of zero-shot geometry foundation models, including VGGT-$\Omega$, which we use offline to densify the sparse nuScenes LiDAR.

Supervised fine-tuning trains the VLA to imitate logged trajectories but does not explicitly penalize collisions. We therefore fine-tune the flow-matching action expert with Flow-GRPO~\cite{flowgrpo,grpo}, using the benchmark metric as the reward. Trajectory groups are sampled without ground-truth ego status, so that the reward reflects the model's own estimate of its state, as at deployment.

We build GeoAuto on Qwen3-VL-2B~\cite{qwen3vl}. On nuScenes without ego status, it achieves an average L2 error of 0.49\,m and a collision rate of 0.09\% under the ST-P3 protocol, and 0.89\,m and 0.27\% under the UniAD protocol. These are the lowest L2 errors among all compared methods and the lowest collision rates among VLAs. On Bench2Drive, GeoAuto achieves the highest driving score (79.69) and efficiency among the compared methods.

In summary, our contributions are as follows:
\begin{itemize}
    \item \textbf{Output-level geometry supervision for driving VLAs.} We require the VLM to predict point maps, a class-agnostic occupancy volume, and the scene flow of that volume from its own visual tokens, with no additional sensor, network, or latency at inference.
    \item \textbf{A controlled study of how geometry should enter a VLA.} On a single backbone, output-level supervision improves planning at no inference cost, whereas input- and feature-level injection do not. We further show that class-agnostic occupancy outperforms semantic occupancy and that the vision encoder must be fully trained.
    \item \textbf{State-of-the-art planning} GeoAuto achieves the lowest L2 and collision rate on nuScenes without ego status, where RL fine-tuning is applied, the highest driving score on Bench2Drive, and the highest PDMS on NAVSIM.
\end{itemize}

\section{Related Work}
\label{sec:related}

\subsection{Vision-Language-Action Models for Driving}
Conventional end-to-end planners supervise intermediate perception tasks, such as detection, mapping, motion forecasting, and, in UniAD, occupancy, and decode a trajectory from their outputs~\cite{uniad,vad,sparsedrive}. More recently, VLMs have been adopted for driving because of their world knowledge and their ability to reason about long-tail scenarios~\cite{drivevlm,senna,emma,orion,recogdrive,opendrivevla,fsdrive}. Dual-system designs pair a slow VLM with such a planner~\cite{drivevlm,senna,diffvla}, while more recent work uses a single model that plans directly~\cite{emma,omnidrive,orion,recogdrive,simlingo,opendrivevla,autovla,unidrivevla}. These models couple the VLM with a continuous action decoder based on a VAE, diffusion, or flow matching~\cite{orion,recogdrive,histvla,unidrivevla}, or use masked diffusion language models~\cite{drivefine,dvlmad,wamdiff}. Reinforcement learning with planning rewards is increasingly used to improve on imitation~\cite{drivedpo,autovla,recogdrive,adathinkdrive,minddrive,nord,drivefine,wamdiff,zhou2026qwen,adr1}, and rasterized synthetic data has been used to scale up imitation learning~\cite{rap}. Many recent VLAs adopt the Mixture-of-Transformers architecture~\cite{mot,moe} popularized by $\pi_0$~\cite{pi0}: a VLM and a separate action expert with their own weights, which interact only through joint self-attention~\cite{drivemoe,huang2026automot,drivevlaw0,vega,unidrivevla,vlga}. UniDriveVLA~\cite{unidrivevla} adds a perception expert with sparse 3D queries, and VLGA~\cite{vlga} adds a geometry expert that takes features from a frozen reconstruction model. GeoAuto follows the three-expert architecture of UniDriveVLA and also uses RL fine-tuning, but keeps its attention pattern unchanged. It replaces the perception expert and its sparse queries with an occupancy expert and dense occupancy queries, and improves geometric understanding through additional prediction targets rather than additional inputs.

\subsection{Geometry in VLMs and VLAs}
The visual features of 2D-pretrained VLMs encode little 3D structure~\cite{li2026spatial,yang2026understanding,zhou2026qwen,s4driver,bai20243d}. We group existing methods by where geometry enters the model.

\paragraph{Input level.} These methods provide the LLM with 3D information computed by an external module: 3D detector queries~\cite{bai20243d}, UniAD-style agent and map tokens~\cite{opendrivevla}, LiDAR or BEV features~\cite{liu2026drivepi,huang2026automot}, 3D-aware Q-Formers~\cite{omnidrive,orion}, depth from a frozen monocular estimator encoded as 3D positional embeddings~\cite{li2026spacedrive,histvla}, or frozen encoder features lifted into a sparse volume~\cite{s4driver}. Notably, OmniDrive reports that plain image patches with a 3D positional encoding outperform its 3D perception module~\cite{omnidrive}.

\paragraph{Feature level.} These methods use the representation of a frozen geometry foundation model~\cite{vggt,vggtomega,dvgt2} through per-layer cross-attention~\cite{Wang_2026_CVPR}, a parameter-isolated expert~\cite{vlga}, token concatenation~\cite{vggtomega}, or gated fusion~\cite{yang2026understanding}, or they align the features of the VLM to it~\cite{li2026spatial,latentwam}. They inherit the domain gap and scale ambiguity of the teacher, which driving-specific reconstruction models aim to reduce~\cite{zuo2026dvgt,dynamicvggt}. At both levels, the VLM receives geometry as input rather than learning it. Sec.~\ref{sec:exp_level} compares representative methods from both levels with ours in a controlled setting.

\paragraph{Output level.} Most closely related to our work are methods that supervise 3D quantities inside the VLA. EMMA co-trains 3D detection and road-graph estimation in text form, which improves perception much more than planning~\cite{emma}. UniDriveVLA supervises sparse detection, map, and motion queries~\cite{unidrivevla}, and other recent methods optimize agent or occupancy tokens jointly with language~\cite{sparseoccvla,perceptwam,occvla}. The closest is OccVLA~\cite{occvla}, which decodes its occupancy queries into semantic occupancy through the frozen VQ-VAE decoder of OccWorld~\cite{occworld} and skips them at inference. Its VLM, however, is fine-tuned only through adapters and plans through text meta-actions. These methods supervise sparse boxes or semantic occupancy using annotated labels; none of them asks the VLM to predict per-pixel metric geometry or explicit 3D motion. In contrast, GeoAuto supervises dense and dynamic targets that require no semantic labels, namely point maps, class-agnostic occupancy, and scene flow, decodes them with lightweight trainable heads, and shows that the geometry is effective only when its gradients reach the vision encoder. DVGT-2~\cite{dvgt2} takes a different approach and plans directly from dense geometry without a language model; GeoAuto retains the language model and trains it to predict geometry.

\section{Method}
\label{sec:method}

\begin{figure*}[t]
\begin{center}
  \includegraphics[width=0.85\linewidth]{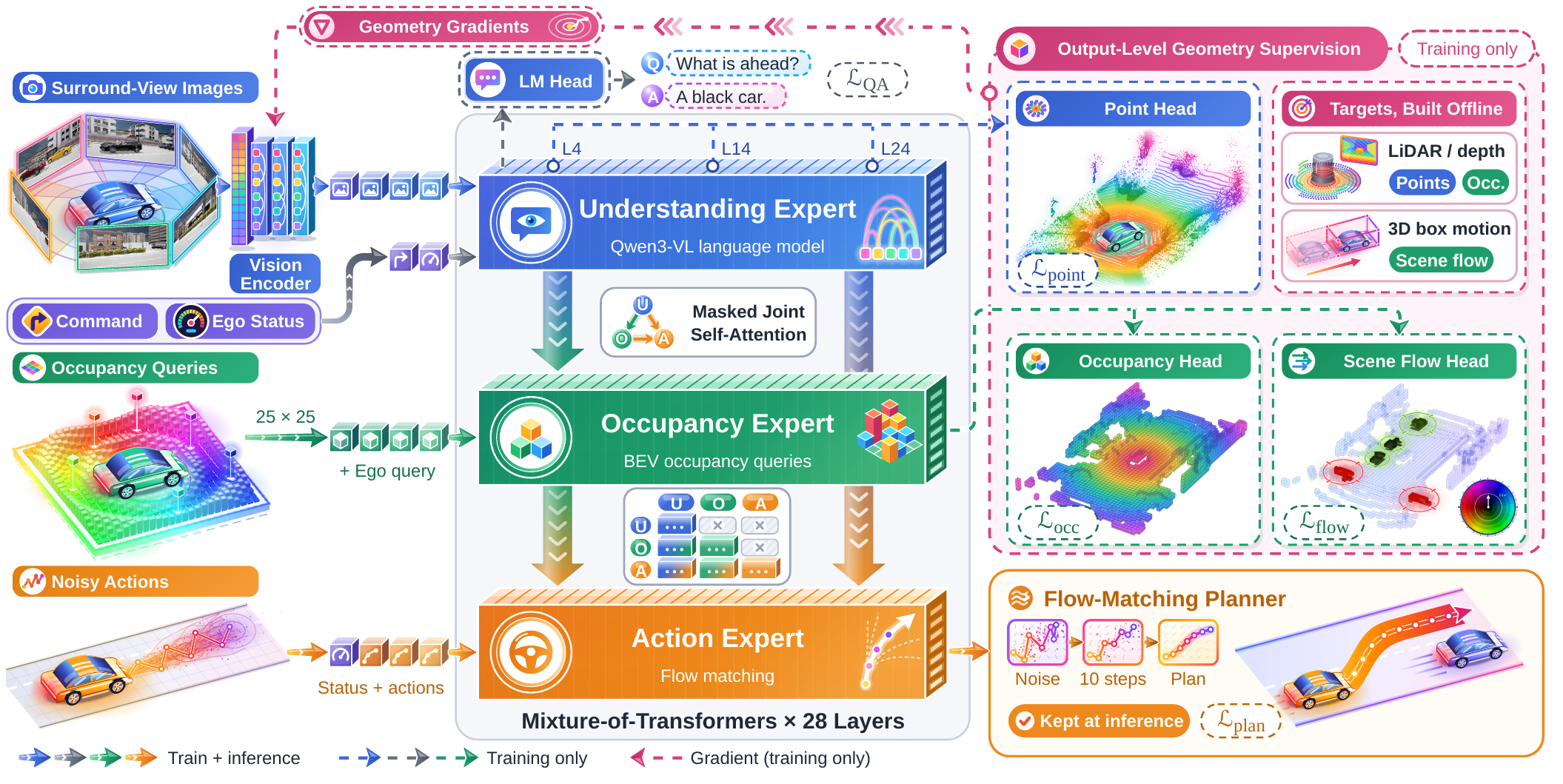}
\end{center}
  \caption{\textbf{Overview of GeoAuto.}
  Three experts with separate weights interact through masked joint self-attention: the understanding expert (U) processes the image tokens, command, and ego status; the occupancy expert (O) processes $25\times25$ BEV occupancy queries and an ego query; and the action expert (A) denoises the trajectory by flow matching.
  In the block-causal mask (center), rows are queries, columns are keys, and $\times$ marks blocked attention.
  During training, a point head predicts a per-pixel point map from the image tokens at layers 4, 14, and 24, while two further heads predict class-agnostic occupancy and its scene flow from the occupancy queries.
  Their gradients reach the vision encoder (pink).
  In the color wheel, hue encodes the direction of motion relative to the ego vehicle and brightness its magnitude over 0.5\,s.
  Dashed components are used only during training; scissors mark where the geometry heads are removed.}
\label{fig:pipeline}
\end{figure*}

\subsection{Overview}
\label{sec:method_overview}

\paragraph{Problem.}
At each time step the model observes the surround-view images of the current frame, a navigation command $c$, and the ego status $s$, and predicts a trajectory $\tau = \{(x_k, y_k, \psi_k)\}_{k=1}^{H}$ of $H$ poses at 2\,Hz in the current ego frame. In the \emph{without-ego-status} setting, the measured $s$ is withheld and the action expert is conditioned instead on the status predicted by the model's own ego query.

\paragraph{Base VLA.}
GeoAuto builds on the Mixture-of-Transformers architecture~\cite{mot}: three transformers of identical depth but separate weights process one interleaved token sequence and interact only through joint self-attention (Fig.~\ref{fig:pipeline}). The \emph{understanding expert} is the Qwen3-VL language model~\cite{qwen3vl}. Its tokens form the \emph{prefix}: a short prompt stating the navigation command and the ego speed and acceleration, followed by the visual tokens of all views from the SigLIP-2 vision encoder of Qwen3-VL. The \emph{occupancy expert} (hidden size 1024) processes $N_o{=}625$ learnable \emph{occupancy queries}, arranged as a $25{\times}25$ bird's-eye-view (BEV) grid, and one ego query. The occupancy queries replace the sparse detection, map, and motion queries of UniDriveVLA, so the number of tokens at inference does not increase. The \emph{action expert} (hidden size 1024) processes the \emph{suffix}: a status token embedding the one-hot command and the ego status, followed by $H$ noisy action tokens fused with a sinusoidal embedding of the flow-matching time. Under the block-causal mask, prefix tokens attend causally among themselves and never see later segments, which preserves the language behavior of the VLM; the occupancy queries attend to the whole prefix and to each other; and the action tokens attend to everything.

\paragraph{Planning head.}
Actions are per-step displacements $a_k = (\Delta x_k, \Delta y_k, \Delta\psi_k)$, normalized by dataset statistics, and the action expert is a conditional flow-matching model. For a flow time $t \sim \mathrm{Beta}(1.5, 1)$ we form $a_t = (1-t)\,a_0 + t\,\epsilon$ with $\epsilon \sim \mathcal{N}(0, I)$ and regress the velocity $u_t = \epsilon - a_0$:
\begin{equation}
\begin{split}
\mathcal{L}_{\mathrm{plan}} = {}& \mathbb{E}_{t,\epsilon}\Big[ w(t)\,\big\| v_\theta(a_t, t \mid \mathcal{C}) - u_t \big\|^2 \Big] \\
&+ \lambda_{\mathrm{wp}}\,\big\| \mathrm{cumsum}_{W}(\hat a_0) - \mathrm{cumsum}(a_0) \big\|^2_{xy},
\end{split}
\label{eq:plan}
\end{equation}
where $\mathcal{C}$ denotes the prefix and the occupancy-expert tokens and $w(t)$ is the Min-SNR weight with $\gamma{=}5$. The second term is a waypoint loss in meters on the de-normalized one-step estimate $\hat a_0$, accumulated by a detached cumulative sum over a window of $W$ steps ($\lambda_{\mathrm{wp}}{=}0.5$). At inference, the trajectory is produced by 10 Euler steps from Gaussian noise; the prefix and occupancy-expert tokens are encoded once, and their key--value cache is shared by all steps.

\subsection{Geometry as Output}
\label{sec:method_output}

The planning loss in Eq.~\eqref{eq:plan} does not explicitly require the visual tokens to encode metric 3D structure; they are trained only through the planning and language objectives. GeoAuto adds three heads that predict the geometry of the scene from the VLM's own tokens: a per-pixel \emph{point map} decoded from the image tokens of the language model (Sec.~\ref{sec:method_point}), and a \emph{class-agnostic occupancy volume} with its \emph{scene flow} decoded from the occupancy queries (Sec.~\ref{sec:method_occ}).

\paragraph{Why supervise the output?}
A prediction target differs from an injected input in three ways. First, it cannot be ignored. A planner trained by imitation can reach a low loss without using an injected depth map or feature stream, because the logged trajectory is largely predictable from the ego state and the coarse layout of the scene~\cite{bevplanner}. A geometry loss, in contrast, can only be reduced by encoding geometry in the tokens from which it is predicted. Second, it shapes the representation used at inference: the gradients reach the vision encoder and the language-model layers that the action expert attends to, rather than a separate adapter. Third, it adds no inference cost, and its targets come from the driving domain: the heads are removed after training, and the targets are metric quantities anchored to LiDAR in the driving data itself, rather than the features of a model trained on other data.

\subsection{Point Map Supervision}
\label{sec:method_point}

The point head predicts the 3D position of every pixel from the language model. We take the hidden states of the image tokens from three layers of the understanding expert (layers 4, 14, and 24 of 28), after joint attention, and decode them with a DPT-style decoder: the features of each layer are normalized, projected, and resized into a feature pyramid, fused from coarse to fine by RefineNet blocks, and upsampled to the input resolution of $544{\times}960$. A $1{\times}1$ convolution outputs, for every pixel $i$ of every view, a 3D point $\hat{\mathbf p}_i$ in the LiDAR frame and a confidence $\hat c_i$. Because these features are taken after the joint attention of the language model, this loss trains not only the vision encoder but also the language-model layers that the action expert attends to.

\paragraph{Targets.}
The target assigns every pixel with a valid depth its metric 3D position in the LiDAR frame. On Bench2Drive, depth is rendered by the simulator's depth cameras. On nuScenes, whose 32-beam LiDAR leaves most pixels without a return, we densify the projected LiDAR depth offline with pseudo-depth from VGGT-$\Omega$~\cite{vggtomega}: each view is scaled to metric depth by its median ratio to the LiDAR, and a frame in which any view disagrees with the LiDAR falls back to accumulated sweeps. VGGT-$\Omega$ is therefore used only to densify LiDAR-verified labels: its scale comes from the LiDAR, it is not used at inference, and our model is ultimately more accurate than it (Sec.~\ref{sec:exp_geom}). Sky pixels, found with a segmentation mask, are assigned the 60\,m range ceiling, so that the sky and distant structures share a consistent ``far'' target.

\paragraph{Loss.}
With $\Omega$ the set of pixels that have a target $\mathbf p_i$, the loss is a confidence-weighted regression~\cite{vggt,zuo2026dvgt} complemented by a depth-consistency term that projects the predicted points into the camera and compares their depth $\hat d_i$ with the target depth $d_i$:
\begin{equation}
\mathcal{L}_{\mathrm{point}} = \frac{1}{|\Omega|}\sum_{i\in\Omega}\Big(\hat c_i\,\big\|\hat{\mathbf p}_i - \mathbf p_i\big\| - \alpha\log \hat c_i\Big)
\;+\;\frac{\lambda_{d}}{|\Omega|}\sum_{i\in\Omega}\big|\hat d_i - d_i\big|,
\label{eq:point}
\end{equation}
with $\alpha{=}0.2$ and $\lambda_d{=}0.1$. Targets are scaled by $0.1$ so that the regression operates on $O(1)$ values, and the largest 2\% of residuals are excluded for robustness to LiDAR outliers. This loss makes the visual representation metric: every image token that the planner attends to must encode the information needed to recover the 3D positions of its patch.

\subsection{Occupancy and Scene Flow}
\label{sec:method_occ}

The occupancy and scene-flow heads provide the model with an explicit 3D representation in the BEV frame in which the trajectory is planned, and supervise both the structure of the scene and its motion.

\paragraph{Class-agnostic occupancy.}
After the occupancy expert, the 625 occupancy queries are projected to a $25{\times}25{\times}128$ BEV latent and decoded by three stride-2 transposed convolutions into a $200{\times}200$ BEV map with 16 height channels, \ie, an occupancy volume $\hat o \in \mathbb{R}^{200\times200\times16}$ covering $[-51.2, 51.2]$\,m laterally and longitudinally and $[-5, 3]$\,m vertically at a resolution of $0.512\times0.512\times0.5$\,m. A voxel of the target $o$ is occupied if at least one LiDAR return of the current sweep falls into it. Since occupied voxels are a small minority, we use a positively re-weighted binary cross-entropy,
\begin{equation}
\mathcal{L}_{\mathrm{occ}} = \mathrm{BCE}_{w^+}(\hat o, o), \qquad w^+ = 10 .
\label{eq:occ}
\end{equation}
We make the occupancy class-agnostic by design. The VLM already distinguishes object categories through language; what it lacks is metric structure, which a geometry-only target provides directly from the raw sweep. Semantic occupancy would mix the two label spaces and tie the supervision to annotated classes; we evaluate this choice in Sec.~\ref{sec:exp_ablation}. Unlike the point map, which is defined on the image planes, the occupancy volume is a complete $360^\circ$ representation in the frame in which the trajectory is planned, including occluded and out-of-view regions.

\paragraph{Scene flow.}
From the same occupancy queries, a parallel decoder of identical architecture predicts, for every voxel, the 3D displacement $\hat{\mathbf f} \in \mathbb{R}^{200\times200\times16\times3}$ of its content to the next keyframe (0.5\,s). The target is derived from the 3D boxes: each LiDAR point inside a box inherits the rigid motion of that box between consecutive keyframes, points outside boxes carry zero flow, and per-point flows are averaged within each occupied voxel. Since moving voxels are a small fraction of the occupied ones, we normalize the static and dynamic parts of the loss separately and fix their ratio,
\begin{equation}
\mathcal{L}_{\mathrm{flow}} = \frac{\mathcal{L}_{\mathrm{s}} + r\,\mathcal{L}_{\mathrm{d}}}{1 + r}, \qquad
\mathcal{L}_{\mathrm{s/d}} = \frac{\sum_{v \in \mathcal{V}_{\mathrm{s/d}}} \|\hat{\mathbf f}_v - \mathbf f_v\|_1}{3\,|\mathcal{V}_{\mathrm{s/d}}|},
\label{eq:flow}
\end{equation}
where $\mathcal{V}_{\mathrm{d}}$ contains the occupied voxels with $\|\mathbf f_v\|_1 > 0.05$\,m and $\mathcal{V}_{\mathrm{s}}$ the remaining occupied voxels; $r{=}3$ gives the dynamic term a constant 75\% share of the loss, independent of how many voxels move in a frame. Scene flow adds temporal information to the representation: it links the occupancy of consecutive frames and requires the model to anticipate where occupied space will move, which is the information a planner needs about other agents.

\subsection{Training Objective}
\label{sec:method_train}

The three targets are complementary: the point map is pixel-aligned and metric but covers only visible surfaces, the occupancy volume is coarser but complete and defined in the planning frame, and scene flow adds motion. All three are predicted from tokens that the action expert attends to, so their losses can only be reduced by encoding geometry in these tokens. The model is trained end to end with
\begin{equation}
\mathcal{L} = \mathcal{L}_{\mathrm{plan}} + \lambda_{\mathrm{p}}\,\mathcal{L}_{\mathrm{point}} + \lambda_{\mathrm{o}}\,\mathcal{L}_{\mathrm{occ}} + \lambda_{\mathrm{f}}\,\mathcal{L}_{\mathrm{flow}} + \lambda_{\mathrm{ar}}\,\mathcal{L}_{\mathrm{QA}},
\label{eq:total}
\end{equation}
with $\lambda_{\mathrm{p}}{=}0.5$ and $\lambda_{\mathrm{o}}{=}1$ throughout; $\lambda_{\mathrm{f}}$, $\lambda_{\mathrm{ar}}$, and $W$ are set per benchmark (supplementary material). $\mathcal{L}_{\mathrm{QA}}$ is the next-token loss on driving and general visual question answering, co-trained in interleaved batches where such data is available, so that the language model retains its language abilities while its visual representation is adapted. The vision encoder is trained in full, the language model through LoRA (rank 64, $\alpha{=}128$), and the two experts and all heads in full, so the gradients of the three geometry losses reach the vision encoder through both the occupancy expert and the language model. After training, the three heads are removed, and the remaining model has the same inputs and number of tokens as the base VLA.

\subsection{Reinforcement Fine-Tuning}
\label{sec:method_rl}

Imitation learning does not explicitly penalize collisions. After supervised training, we therefore fine-tune the action expert with Flow-GRPO~\cite{flowgrpo}, which applies group-relative policy optimization~\cite{grpo} to the denoising process of a flow-matching model. For each scene, we sample $G{=}8$ trajectories by replacing the flow ODE with its marginal-preserving SDE, normalize their rewards within the group to obtain advantages, and keep the policy close to the supervised model with a KL penalty. On nuScenes, the reward is $R = -\big(\mathrm{L2} + 10\,\mathrm{Col}\big) - R_{\mathrm{g}}$, where L2 is the displacement error, Col is the collision indicator from the official evaluation code, and $R_{\mathrm{g}}$ penalizes driving backward and starting to move when the logged vehicle is stationary. Rollouts are sampled without ground-truth ego status, as in evaluation. Only the action expert is updated, so the geometry-aware representation is kept fixed. Hyperparameters are listed in the supplementary material.

\section{Experiments}
\label{sec:exp}

\subsection{Experimental Setup}
\label{sec:exp_setup}

\paragraph{Benchmarks.} On nuScenes~\cite{nuscenes}, we follow UniDriveVLA~\cite{unidrivevla} and report the L2 error and the collision rate at 1, 2, and 3\,s on the validation set under the ST-P3~\cite{stp3} and UniAD~\cite{uniad} protocols, with and without ego status as input. On Bench2Drive~\cite{bench2drive}, we train on the official base set and report the closed-loop Driving Score (DS) and Success Rate (SR) over the 220 evaluation routes in CARLA. On NAVSIM~\cite{navsim}, we follow the QwenDrive~\cite{zhou2026qwen} protocol and report the PDMS; details are given in the appendix (Sec.~\ref{sec:supp_navsim}).

\paragraph{Implementation.} GeoAuto is initialized from the stage-1 checkpoint of UniDriveVLA~\cite{unidrivevla}, \ie, Qwen3-VL-2B~\cite{qwen3vl} fine-tuned on large-scale driving question answering, and takes all surround views at $544\times960$. Geometry targets are built as described in Sec.~\ref{sec:method}, and all models are trained on NVIDIA H800 GPUs. Hyperparameters, target construction, and RL settings for each benchmark are listed in the supplementary material.

\subsection{Main Results}
\label{sec:exp_main}

\paragraph{nuScenes.} Tab.~\ref{tab:nuscenes_planning} reports open-loop planning results. We focus on the setting without ego status, where the planner cannot use the measured ego state as a shortcut~\cite{bevplanner}. In this setting, GeoAuto achieves the lowest L2 among all methods under both protocols and the lowest collision rate among VLAs. Even without RL, it outperforms UniDriveVLA~\cite{unidrivevla} and VLGA~\cite{vlga}, which share our backbone, in both L2 and collision rate. With ego status, GeoAuto achieves the lowest average collision rate under both protocols and the lowest L2 among methods built on Qwen3-VL.

\begin{table*}[th]
\caption{End-to-end open-loop planning on nuScenes under the ST-P3 and UniAD protocols. $^*$: uses ego-status information. $^\dagger$: as marked in the original source. $^\ddagger$: SparseDrive re-evaluated following the protocol of GPT-Driver~\citep{gptdriver}. Best results within each group are in \textbf{bold}.}
\label{tab:nuscenes_planning}
\begin{center}
\centering
\footnotesize
\resizebox{\linewidth}{!}{%
\begin{tabular}{l cccc cccc cccc cccc l}
\toprule
\multirow{3}{*}{\textbf{Method}} & \multicolumn{8}{c}{\textbf{ST-P3 metrics}} & \multicolumn{8}{c}{\textbf{UniAD metrics}} & \multirow{3}{*}{\textbf{LLM}} \\
\cmidrule(lr){2-9} \cmidrule(lr){10-17}
 & \multicolumn{4}{c}{L2 (m) $\downarrow$} & \multicolumn{4}{c}{Collision (\%) $\downarrow$} & \multicolumn{4}{c}{L2 (m) $\downarrow$} & \multicolumn{4}{c}{Collision (\%) $\downarrow$} & \\
\cmidrule(lr){2-5} \cmidrule(lr){6-9} \cmidrule(lr){10-13} \cmidrule(lr){14-17}
 & 1s & 2s & 3s & Avg. & 1s & 2s & 3s & Avg. & 1s & 2s & 3s & Avg. & 1s & 2s & 3s & Avg. & \\
\midrule
\multicolumn{18}{l}{\textit{Methods with ego status}} \\
ST-P3$^*$~\citep{stp3} & 1.33 & 2.11 & 2.90 & 2.11 & 0.23 & 0.62 & 1.27 & 0.71 & -- & -- & -- & -- & -- & -- & -- & -- & -- \\
VAD$^*$~\citep{vad} & 0.17 & 0.34 & 0.60 & 0.37 & 0.04 & 0.27 & 0.67 & 0.33 & -- & -- & -- & -- & -- & -- & -- & -- & -- \\
UniAD$^*$~\citep{uniad} & -- & -- & -- & -- & -- & -- & -- & -- & 0.20 & 0.42 & \textbf{0.75} & 0.46 & 0.02 & 0.25 & 0.84 & 0.37 & -- \\
RDA-Driver$^*$~\citep{rdadriver} & 0.17 & 0.37 & 0.69 & 0.40 & 0.01 & 0.05 & 0.26 & 0.10 & 0.23 & 0.73 & 1.54 & 0.80 & \textbf{0.00} & 0.13 & 0.83 & 0.32 & LLaVA-7B \\
BEV-Planner$^*$~\citep{bevplanner} & 0.16 & 0.32 & 0.57 & 0.35 & \textbf{0.00} & 0.29 & 0.73 & 0.34 & -- & -- & -- & -- & -- & -- & -- & -- & -- \\
HPP$^*$~\citep{hpp} & 0.26 & 0.37 & 0.59 & 0.40 & 0.02 & 0.05 & \textbf{0.11} & 0.06 & 0.30 & 0.61 & 1.15 & 0.72 & 0.03 & 0.07 & \textbf{0.35} & \textbf{0.15} & -- \\
OmniDrive$^*$~\citep{omnidrive} & \textbf{0.14} & 0.29 & 0.55 & 0.33 & \textbf{0.00} & 0.13 & 0.78 & 0.30 & -- & -- & -- & -- & -- & -- & -- & -- & LLaVA-7B \\
ORION$^*$~\citep{orion} & 0.17 & 0.31 & 0.55 & 0.34 & 0.05 & 0.25 & 0.80 & 0.37 & -- & -- & -- & -- & -- & -- & -- & -- & LLaVA-7B \\
FSDrive$^{*\dagger}$~\citep{fsdrive} & \textbf{0.14} & \textbf{0.25} & \textbf{0.46} & \textbf{0.28} & 0.03 & 0.06 & 0.21 & 0.10 & \textbf{0.18} & \textbf{0.39} & 0.77 & \textbf{0.45} & \textbf{0.00} & 0.06 & 0.42 & 0.16 & Qwen2-VL-3B \\
AutoVLA$^*$~\citep{autovla} & 0.25 & 0.46 & 0.73 & 0.48 & 0.07 & 0.07 & 0.26 & 0.13 & 0.33 & 0.81 & 1.45 & 0.86 & 0.08 & 0.11 & 0.85 & 0.35 & Qwen2.5-VL-3B \\
OpenDriveVLA$^*$~\citep{opendrivevla} & \textbf{0.14} & 0.30 & 0.55 & 0.33 & 0.02 & 0.07 & 0.22 & 0.10 & 0.19 & 0.58 & 1.24 & 0.67 & 0.02 & 0.18 & 0.70 & 0.30 & Qwen2.5-VL-3B \\
UniDriveVLA$^*$~\citep{unidrivevla} & 0.23 & 0.40 & 0.65 & 0.43 & 0.04 & 0.09 & 0.18 & 0.10 & 0.30 & 0.69 & 1.32 & 0.77 & 0.03 & 0.13 & 0.52 & 0.23 & Qwen3-VL-2B \\
VLGA$^*$~\citep{vlga} & 0.21 & 0.39 & 0.64 & 0.41 & 0.03 & 0.07 & 0.19 & 0.10 & 0.28 & 0.67 & 1.31 & 0.75 & 0.02 & 0.12 & 0.60 & 0.24 & Qwen3-VL-2B \\
\rowcolor{gray!10} \textbf{GeoAuto (Ours)}$^*$ & 0.18 & 0.32 & 0.55 & 0.35 & 0.02 & 0.04 & 0.12 & 0.06 & 0.23 & 0.57 & 1.18 & 0.66 & \textbf{0.00} & 0.07 & 0.40 & 0.16 & Qwen3-VL-2B \\
\rowcolor{gray!10} \textbf{GeoAuto (Ours)$^*$ + RL} & 0.16 & 0.31 & 0.54 & 0.34 & 0.02 & \textbf{0.03} & \textbf{0.11} & \textbf{0.05} & 0.21 & 0.55 & 1.17 & 0.64 & \textbf{0.00} & \textbf{0.05} & 0.40 & \textbf{0.15} & Qwen3-VL-2B \\
\midrule
\multicolumn{18}{l}{\textit{Methods without ego status}} \\
VAD~\citep{vad} & 0.41 & 0.70 & 1.05 & 0.72 & 0.03 & 0.19 & 0.43 & 0.21 & -- & -- & -- & -- & -- & -- & -- & -- & -- \\
UniAD~\citep{uniad} & 0.45 & 0.70 & 1.04 & 0.73 & 0.62 & 0.58 & 0.63 & 0.61 & 0.59 & 1.01 & \textbf{1.48} & 1.03 & 0.16 & 0.51 & 1.64 & 0.77 & -- \\
ELM~\citep{elm} & -- & -- & -- & -- & -- & -- & -- & -- & 0.34 & 1.23 & 2.57 & 1.38 & 0.12 & 0.50 & 2.36 & 0.99 & BLIP2-2.7B \\
OccWorld~\citep{occworld} & 0.39 & 0.73 & 1.18 & 0.77 & 0.11 & 0.19 & 0.67 & 0.32 & 0.52 & 1.27 & 2.41 & 1.40 & 0.12 & 0.40 & 2.08 & 0.87 & GPT3-like \\
BEV-Planner~\citep{bevplanner} & 0.30 & 0.52 & 0.83 & 0.55 & 0.10 & 0.37 & 1.30 & 0.59 & -- & -- & -- & -- & -- & -- & -- & -- & -- \\
HPP~\citep{hpp} & 0.41 & 0.61 & 0.86 & 0.63 & 0.03 & 0.08 & 0.24 & 0.12 & 0.48 & 0.91 & 1.54 & 0.97 & 0.03 & 0.17 & 0.68 & 0.29 & -- \\
SparseDrive$^\ddagger$~\citep{sparsedrive} & 0.28 & 0.53 & 0.84 & 0.55 & 0.03 & \textbf{0.05} & \textbf{0.15} & \textbf{0.08} & 0.38 & 0.92 & 1.66 & 0.99 & 0.02 & \textbf{0.08} & \textbf{0.53} & \textbf{0.21} & -- \\
OmniDrive~\citep{omnidrive} & 0.40 & 0.80 & 1.32 & 0.84 & 0.04 & 0.46 & 2.32 & 0.94 & -- & -- & -- & -- & -- & -- & -- & -- & LLaVA-7B \\
FSDrive~\citep{fsdrive} & 0.28 & 0.52 & 0.80 & 0.53 & 0.06 & 0.13 & 0.32 & 0.17 & 0.40 & 0.89 & 1.60 & 0.96 & 0.07 & 0.12 & 1.02 & 0.40 & Qwen2-VL-3B \\
UniDriveVLA~\citep{unidrivevla} & 0.28 & 0.51 & 0.82 & 0.54 & 0.08 & 0.13 & 0.31 & 0.17 & 0.37 & 0.89 & 1.62 & 0.96 & 0.08 & 0.27 & 0.88 & 0.41 & Qwen3-VL-2B \\
VLGA~\citep{vlga} & 0.26 & 0.50 & 0.81 & 0.52 & 0.03 & 0.10 & 0.28 & 0.14 & 0.36 & 0.88 & 1.60 & 0.95 & 0.02 & 0.25 & 0.78 & 0.35 & Qwen3-VL-2B \\
\rowcolor{gray!10} \textbf{GeoAuto (Ours)} & 0.26 & 0.48 & 0.77 & 0.50 & \textbf{0.02} & 0.08 & 0.23 & 0.11 & 0.34 & 0.84 & 1.55 & 0.91 & \textbf{0.00} & 0.18 & 0.70 & 0.29 & Qwen3-VL-2B \\
\rowcolor{gray!10} \textbf{GeoAuto (Ours) + RL} & \textbf{0.24} & \textbf{0.46} & \textbf{0.76} & \textbf{0.49} & \textbf{0.02} & 0.07 & 0.20 & 0.09 & \textbf{0.33} & \textbf{0.82} & 1.53 & \textbf{0.89} & \textbf{0.00} & 0.15 & 0.67 & 0.27 & Qwen3-VL-2B \\
\bottomrule
\end{tabular}}
\end{center}
\end{table*}

\paragraph{Bench2Drive.} In closed-loop evaluation (Tab.~\ref{tab:b2d_leaderboard}), GeoAuto achieves the highest Driving Score and efficiency among all compared methods, with a success rate comparable to the strongest VLAs. The per-skill results in the supplementary material show the highest mean success rate, with the largest gains in merging and giving way, both of which require judging the gap to other agents. Like other recent VLA planners, GeoAuto has a low comfort score, which our method does not target.


\begin{table}[th]
\caption{Closed-loop evaluation on Bench2Drive (CARLA, 220 official routes). DS: Driving Score. SR: Success Rate, the fraction of routes completed with a perfect score. Effi.: Efficiency. Comf.: Comfort. Avg.\ L2 is the open-loop 2\,s planning error on the Bench2Drive validation split. Best results are in \textbf{bold}.}
\label{tab:b2d_leaderboard}
\begin{center}
\footnotesize
\setlength{\tabcolsep}{3pt}
\fitwidth{%
\begin{tabular}{@{}l ccccc@{}}
\toprule
\textbf{Method} & \textbf{Avg. L2} $\downarrow$ & \textbf{DS} $\uparrow$ & \textbf{SR (\%)} $\uparrow$ & \textbf{Effi.} $\uparrow$ & \textbf{Comf.} $\uparrow$ \\
\midrule
AD-MLP~\citep{admlp} & 3.64 & 18.05 & 0.00 & 48.45 & 22.63 \\
VAD~\citep{vad} & 0.91 & 42.35 & 15.00 & 157.94 & 46.01 \\
SparseDrive~\citep{sparsedrive} & 0.87 & 44.54 & 16.71 & 170.21 & 48.63 \\
GenAD~\citep{genad} & -- & 44.81 & 15.90 & -- & -- \\
UniAD~\citep{uniad} & 0.73 & 45.81 & 16.36 & 129.21 & 43.58 \\
MomAD~\citep{momad} & 0.82 & 47.91 & 18.11 & 174.91 & \textbf{51.20} \\
SeerDrive~\citep{seedrive} & 0.66 & 58.32 & 30.17 & -- & -- \\
DriveDPO~\citep{drivedpo} & -- & 62.02 & 30.62 & 166.80 & 26.79 \\
ThinkTwice~\citep{thinktwice} & 0.95 & 62.44 & 31.23 & 69.33 & 16.22 \\
DriveTransformer~\citep{drivetransformer} & 0.62 & 63.46 & 35.01 & 100.64 & 20.78 \\
DriveAdapter~\citep{driveadapter} & 1.01 & 64.22 & 33.08 & 70.22 & 16.01 \\
RAP~\citep{rap} & -- & 66.42 & 37.27 & 165.47 & 23.63 \\
ReCogDrive~\citep{recogdrive} & -- & 71.36 & 45.45 & 138.18 & 17.45 \\
DriveMoE~\citep{drivemoe} & \textbf{0.38} & 74.22 & 48.64 & 175.96 & 15.31 \\
ORION~\citep{orion} & 0.68 & 77.74 & \textbf{54.62} & 151.48 & 17.38 \\
UniDriveVLA~\citep{unidrivevla} & 0.72 & 78.37 & 51.82 & 198.86 & 11.78 \\
VLGA~\citep{vlga} & 0.69 & 79.08 & 52.73 & 194.63 & 13.06 \\
\rowcolor{gray!10} \textbf{GeoAuto (Ours)} & 0.63 & \textbf{79.69} & 50.91 & \textbf{200.10} & 8.97 \\
\bottomrule
\end{tabular}}
\end{center}
\end{table}

\subsection{Where Should Geometry Enter?}
\label{sec:exp_level}

Tab.~\ref{tab:geometry_level_main} compares the three levels of Fig.~\ref{fig:teaser}. All variants start from the same model with occupancy and scene-flow supervision (row~3 of Tab.~\ref{tab:ablation_geom}) and add pixel-level geometry in one of three ways: monocular depth encoded as 3D positional embeddings (input level, re-implementing SpaceDrive~\cite{li2026spacedrive}), frozen VGGT features cross-attended into every layer of the language model (feature level, re-implementing VGGDrive~\cite{Wang_2026_CVPR}), or our point-map target (output level). All training settings are identical.

\begin{table}[t]
\caption{\textbf{Where geometry enters.} Pixel-level geometry added to the same occupancy-supervised model (row~3 of Tab.~\ref{tab:ablation_geom}) as input, as features, or as output. Average L2 (m) on nuScenes (ST-P3) without / with ego status. Per-horizon results are in the supplementary material.}
\label{tab:geometry_level_main}
\centering
\footnotesize
\setlength{\tabcolsep}{3pt}
\fitwidth{%
\begin{tabular}{@{}llcccc@{}}
\toprule
\textbf{Pixel geometry} & \textbf{Level} & \textbf{L2} w/o $\downarrow$ & \textbf{L2} w/ $\downarrow$ & \textbf{Lat.} (ms) $\downarrow$ & \textbf{Mem.} (GB) $\downarrow$ \\
\midrule
None (row 3) & -- & 0.517 & 0.361 & \textbf{514} & \textbf{6.4} \\
SpaceDrive~\cite{li2026spacedrive} & input & 0.541 & 0.365 & 705 & 12.7 \\
VGGDrive~\cite{Wang_2026_CVPR} & feature & 0.524 & 0.364 & 832 & 11.2 \\
\rowcolor{gray!10} \textbf{Point map (Ours)} & output & \textbf{0.502} & \textbf{0.351} & \textbf{514} & \textbf{6.4} \\
\bottomrule
\end{tabular}}
\end{table}

Only output-level supervision improves planning, both with and without ego status, whereas both injection methods slightly increase L2. This is consistent with reports that borrowed geometry features bring little gain under standard fine-tuning~\cite{yang2026understanding,latentwam}, and with Sec.~\ref{sec:method_output}: a planner can ignore an injected signal, but not a prediction target. Moreover, each injection method runs a frozen expert on every frame, adding 37--62\% latency and nearly doubling peak memory, whereas our heads are removed at inference.

\subsection{Ablation Study}
\label{sec:exp_ablation}

Tab.~\ref{tab:ablation_geom} adds the components of GeoAuto one at a time to the base VLA trained with the planning loss alone (row~1), and each component reduces L2 both with and without ego status. Class-agnostic occupancy yields the largest gain, from 0.564 to 0.519\,m without ego status (row~2). Scene flow has a small effect (0.517\,m), mainly at 3\,s. The point map reduces L2 to 0.502\,m (row~4), with a gain that grows from 0.004\,m at 1\,s to 0.026\,m at 3\,s; because it supervises the image tokens of the language model directly, it adds information beyond the BEV latent. Flow-GRPO further reduces L2 to 0.489\,m without and 0.337\,m with ego status (row~5).

\begin{table}[t]
\caption{Ablation on nuScenes (ST-P3 protocol, L2 in meters). Row~1 is the base VLA trained with the planning loss alone; rows 2--5 add components incrementally. \textbf{Occ}: occupancy queries with class-agnostic occupancy supervision. \textbf{SF}: scene flow. \textbf{Point}: dense point map. \textbf{RL}: Flow-GRPO. Row~6$^{\dagger}$ equals row~4 with 18-class semantic occupancy; row~7$^{\star}$ equals row~4 with a frozen vision encoder. The last column evaluates the same weights with ground-truth ego status.}
\label{tab:ablation_geom}
\centering
\footnotesize
\setlength{\tabcolsep}{2pt}
\fitwidth{%
\begin{tabular}{@{}c|cccc|cccc|c@{}}
\toprule
 & \multicolumn{4}{c|}{\textbf{Components}} & \multicolumn{4}{c|}{\textbf{w/o ego status}} & \textbf{w/ ego} \\
\cmidrule(lr){2-5} \cmidrule(lr){6-9} \cmidrule(lr){10-10}
\# & Occ & SF & Point & RL & 1s & 2s & 3s & Avg. & Avg. \\
\midrule
1 &            &            &            &            & 0.286 & 0.539 & 0.867 & 0.564 & 0.385 \\
2 & \checkmark &            &            &            & 0.259 & 0.494 & 0.804 & 0.519 & 0.362 \\
3 & \checkmark & \checkmark &            &            & 0.260 & 0.492 & 0.799 & 0.517 & 0.361 \\
4 & \checkmark & \checkmark & \checkmark &            & 0.256 & 0.478 & 0.773 & 0.502 & 0.351 \\
5 & \checkmark & \checkmark & \checkmark & \checkmark & \textbf{0.243} & \textbf{0.465} & \textbf{0.759} & \textbf{0.489} & \textbf{0.337} \\
\midrule
6$^{\dagger}$ & \checkmark & \checkmark & \checkmark &            & 0.266 & 0.500 & 0.811 & 0.526 & 0.356 \\
7$^{\star}$   & \checkmark & \checkmark & \checkmark &            & 0.269 & 0.504 & 0.811 & 0.528 & 0.366 \\
\bottomrule
\end{tabular}}
\end{table}

\paragraph{Class-agnostic vs.\ semantic occupancy.}
Row~6 replaces our target with the 18-class semantic occupancy of UniDriveVLA~\cite{unidrivevla}, a frozen OccWorld~\cite{occworld} decoder supervised with Occ3D~\cite{occ3d} labels. L2 increases from 0.502 to 0.526\,m, and the gap widens from 0.010\,m at 1\,s to 0.038\,m at 3\,s. The class-agnostic target directly encodes where free space lies ahead, whereas the semantic target spends capacity on categories that the language model already provides. Since the two variants also differ in label source and decoder, we compare them as a whole: dense semantic labels are not needed, and a geometric target is more effective.

\paragraph{Training the vision encoder.}
Row~7 is row~4 with a frozen vision encoder. L2 increases from 0.502 to 0.528\,m without and from 0.351 to 0.366\,m with ego status, which is worse than row~2 with occupancy supervision only. The geometry targets thus retain less than 60\% of their gain: later layers can only reorganize what a 2D-pretrained encoder provides, in line with the finding that depth information is largely lost in the encoder~\cite{yang2026understanding}. Output-level supervision is effective because its gradients reach the encoder, which feature-level methods typically keep frozen.

\subsection{Quality of the Learned Geometry}
\label{sec:exp_geom}

Although the point head is removed at deployment, its accuracy indicates how much metric structure the visual tokens encode. On nuScenes, the depth predicted by our planning model reaches an AbsRel of 0.173 against single-sweep LiDAR, better than Depth Anything 3~\cite{da3} (0.266) and VGGT-$\Omega$~\cite{vggtomega} (0.188), even when the latter is given a per-frame scale fitted to the ground-truth LiDAR, and at every distance range up to 60\,m. Since VGGT-$\Omega$ provides our densified targets, the model is not limited by its label source, likely because LiDAR verification removes the failure cases and scale ambiguity of the teacher. The baselines are applied zero-shot, so these results do not rank geometry models; they show that the visual tokens of GeoAuto encode accurate metric 3D structure. Full results are in the supplementary material.

\section{Conclusion}
\label{sec:conclusion}

We presented GeoAuto, which improves the geometric understanding of a driving VLA by requiring it to predict geometry rather than receive it as input. GeoAuto trains the VLM to predict per-pixel point maps, a class-agnostic occupancy volume, and the scene flow of that volume from its own visual tokens. The geometry heads are removed after training, so the deployed model is a camera-only VLA with the same inference cost as its base model. In a controlled comparison, this output-level supervision improves planning, whereas input- and feature-level injection do not, provided that the target is class-agnostic and that its gradients reach a fully trained vision encoder.

{
    \small
    \bibliographystyle{ieeenat_fullname}
    \bibliography{main}
}

\clearpage
\setcounter{page}{1}
\maketitlesupplementary

\section{More Implementation Details}
\label{sec:supp_impl}

\subsection{Supervised Training}
Tab.~\ref{tab:supp_hparams} lists the hyperparameters of the supervised stage. Architecture and losses are shared across benchmarks. The vision encoder is trained in full, and the language model is trained through LoRA with rank 64 and $\alpha{=}128$ on the query, key, value, output, gate, up, and down projections; the occupancy and action experts and all heads are trained in full. We optimize with AdamW and apply no geometric data augmentation.

On NAVSIM and Bench2Drive, two question-answering samples per GPU are interleaved with every planning batch and supervised with the next-token loss. The driving datasets are LingoQA~\cite{lingoqa}, DriveLM~\cite{drivelm}, and the QA data of Senna~\cite{senna} on NAVSIM, and Chat-B2D~\cite{orion} together with scene and trajectory question answering on Bench2Drive; a 90k-sample subset of FineVision~\cite{finevision} provides general visual question answering on both. At inference, trajectories are generated with 10 Euler steps of the flow ODE.

\begin{table}[t]
\caption{Hyperparameters of supervised training. All runs take $544\times960$ input per view and use AdamW with a learning rate of $10^{-4}$ under a cosine schedule with gradient clipping at 1.0. $\lambda_{\mathrm{p}}, \lambda_{\mathrm{o}}, \lambda_{\mathrm{f}}, \lambda_{\mathrm{ar}}$ weight the point, occupancy, flow, and question-answering losses.}
\label{tab:supp_hparams}
\centering
\footnotesize
\setlength{\tabcolsep}{2pt}
\begin{tabular}{@{}lccc@{}}
\toprule
 & nuScenes & NAVSIM & Bench2Drive \\
\midrule
Cameras & 6 & 8 & 6 \\
Planning horizon & 3\,s, $(x,y)$ & 4\,s, $(x,y,\psi)$ & 3\,s, $(x,y)$ \\
Weight decay & $10^{-7}$ & $0.01$ & $0.01$ \\
Warm-up iterations & 500 & 1,000 & 500 \\
Global batch size & 32 & 128 & 128 \\
Iterations & 20.2k & 67.6k & 13.8k \\
$\lambda_{\mathrm{p}}/\lambda_{\mathrm{o}}/\lambda_{\mathrm{f}}/\lambda_{\mathrm{ar}}$ & 0.5/1/0.5/-- & 0.5/1/2/1 & 0.5/1/2/1 \\
Waypoint window $W$ & 3 & 4 & 3 \\
GPUs (H800) & 8 & 128 & 128 \\
\bottomrule
\end{tabular}
\end{table}
\subsection{Reinforcement Learning}
Reinforcement fine-tuning is applied on nuScenes only; the Bench2Drive and NAVSIM results are obtained with the supervised model. Tab.~\ref{tab:supp_rl} lists the settings of Flow-GRPO. The policy is initialized from the supervised model of Tab.~\ref{tab:nuscenes_planning}, and only the action expert is updated. We use the standard Flow-GRPO rollout, which injects noise at every denoising step.

\begin{table}[t]
\caption{Flow-GRPO settings on nuScenes. $R_{\mathrm{g}}$ is the penalty for driving backward and for starting to move when the logged vehicle is stationary (Sec.~\ref{sec:method_rl}).}
\label{tab:supp_rl}
\centering
\footnotesize
\begin{tabular}{@{}lc@{}}
\toprule
Reward & $-(\mathrm{L2}+10\,\mathrm{Col})-R_{\mathrm{g}}$ \\
Group size $G$ & 8 \\
SDE noise scale & 0.5 \\
Stochastic steps & all 10 \\
PPO clip $\epsilon$ & 0.2 \\
KL weight $\beta$ & 0.04$\rightarrow$0.01 \\
FM tether weight & 1.0 \\
Learning rate & $10^{-5}$, cosine \\
Scenes per iteration & 8 \\
Iterations & 10.5k \\
GPUs (H800) & 8 \\
\bottomrule
\end{tabular}
\end{table}

\subsection{Geometry Targets}
\label{sec:supp_targets}

\paragraph{NAVSIM.} The point-map target is the current LiDAR sweep projected into each of the eight cameras with the calibrated, distortion-aware camera model. LiDAR points that fall outside a camera's true field of view are removed, and sky pixels, found with a segmentation mask, are set to the 60\,m depth ceiling. Occupancy is obtained by voxelizing the current sweep on the $200\times200\times16$ grid, and the scene flow by assigning each LiDAR point inside an annotated box the rigid motion of that box to the next keyframe and averaging within each occupied voxel.

\paragraph{nuScenes.} For the point map, VGGT-$\Omega$~\cite{vggtomega} predicts depth for the six views of each keyframe, and each view is scaled to metric depth by its median ratio to the LiDAR depth. A view is rejected when, against the LiDAR, $\delta_1 < 0.75$ or AbsRel $\geq 1.0$. If any view of a frame is rejected, all six views use the accumulated LiDAR instead, so that no frame mixes dense and sparse targets. Sky pixels are set to the maximum depth. Occupancy and flow use the keyframe sweep together with the four preceding sweeps, ego-motion compensated: static content is accumulated over all five sweeps, whereas dynamic content is taken from the keyframe only, so that moving objects stay sharp. Per-point flows are averaged within each occupied voxel, as on NAVSIM.

\paragraph{Bench2Drive.} The point-map target is the dense depth rendered by the CARLA depth cameras, clipped at the maximum depth. Occupancy and scene flow are built from the simulated LiDAR and the ground-truth boxes as on NAVSIM.

\section{Details of the Geometry-Level Comparison}
\label{sec:geometry_level}

Tab.~\ref{tab:geometry_level} gives the per-horizon results of Tab.~\ref{tab:geometry_level_main}; the setup is described in Sec.~\ref{sec:exp_level}.

\paragraph{Re-implementation.} Both methods are implemented in our codebase following their released code and are trained exactly like the other rows; only the geometry pathway differs.
\emph{SpaceDrive.} A frozen UniDepthV2 (ViT-L/14) predicts depth for each $544\times960$ view. The depth is pooled to the $17\times30$ token grid, lifted to 3D with the camera parameters, encoded with the 3D sinusoidal positional encoding of SpaceDrive scaled by a learnable factor, and added to the image-patch embeddings. Since our action expert outputs the trajectory directly rather than as coordinate text, the 3D encoding of coordinate tokens and the coordinate decoding loss are not used.
\emph{VGGDrive.} A frozen VGGT-$\Omega$ (1B) processes the six $544\times960$ views on every frame. After each of the 28 language-model layers, the image tokens cross-attend to the final-layer VGGT tokens with a camera embedding, and the result is added back through an MLP (147.3M trainable parameters in total). The original method first trains these adapters with the VLM frozen; we train them jointly with the rest of the model from the start, as for the other rows.

\paragraph{Latency and memory.} We time the full inference pass with CUDA events, covering the vision encoder, the frozen expert, the language model, the 10 Euler denoising steps, and post-processing; data loading is excluded. We report the median over 60 frames after 10 warm-up frames and the peak memory allocated by PyTorch, with all variants measured in the same process on the same GPU. Our geometry heads are not executed at inference, so our model and the starting model share one measurement.

\begin{table*}[t]
\centering
\small
\setlength{\tabcolsep}{5pt}
\caption{Per-horizon results of Tab.~\ref{tab:geometry_level_main}. L2 on the nuScenes validation set without and with ground-truth ego status.}
\label{tab:geometry_level}
\begin{tabular}{l l cccc cccc cc}
\toprule
\multirow{2}{*}{\textbf{Method}} & \multirow{2}{*}{\textbf{Geometry}} & \multicolumn{4}{c}{\textbf{L2 (m)} $\downarrow$ w/o ego status} & \multicolumn{4}{c}{\textbf{L2 (m)} $\downarrow$ w/ ego status} & \multirow{2}{*}{\shortstack{\textbf{Latency}\\(ms) $\downarrow$}} & \multirow{2}{*}{\shortstack{\textbf{Peak mem.}\\(GB) $\downarrow$}} \\
\cmidrule(lr){3-6} \cmidrule(lr){7-10}
 & & 1s & 2s & 3s & Avg. & 1s & 2s & 3s & Avg. & & \\
\midrule
Occ + SF (no pixel geometry)       & --            & 0.260 & 0.492 & 0.799 & 0.517 & 0.180 & 0.331 & 0.571 & 0.361 & \textbf{514} & \textbf{6.4} \\
SpaceDrive~\cite{li2026spacedrive} & input-level   & 0.271 & 0.516 & 0.837 & 0.541 & 0.180 & 0.335 & 0.580 & 0.365 & 705 & 12.7 \\
VGGDrive~\cite{Wang_2026_CVPR}     & feature-level & 0.268 & 0.499 & 0.804 & 0.524 & 0.190 & 0.335 & 0.567 & 0.364 & 832 & 11.2 \\
\rowcolor{gray!15}
\textbf{Ours}                      & output-level  & \textbf{0.256} & \textbf{0.478} & \textbf{0.773} & \textbf{0.502} & \textbf{0.180} & \textbf{0.322} & \textbf{0.552} & \textbf{0.351} & \textbf{514} & \textbf{6.4} \\
\bottomrule
\end{tabular}
\end{table*}

\section{Geometry Evaluation}
\label{sec:supp_geom}
\paragraph{NAVSIM.} We evaluate the per-pixel 3D points predicted by the point head of our planning model on all 12,146 scored keyframes of NAVSIM navtest.
Ground truth is obtained by un-projecting single-sweep LiDAR depth into the ego frame using the calibrated intrinsics and extrinsics.
Only pixels with a LiDAR return are scored; sky pixels are excluded.
We report the 3D end-point error (EPE$_{3D}$), depth MAE, mean signed depth error (Bias), AbsRel, $\delta_{1.25}$, and the fraction of pixels with EPE$_{3D}<1$\,m.

We compare against three recent feed-forward geometry models: VGGT-$\Omega$~\cite{vggtomega}, Depth Anything 3 (DA3-Nested-Giant)~\cite{da3}, and DVGT-2~\cite{dvgt2}.
All methods receive the same input: the 8 surround-view images of a single timestep, processed jointly.
All predictions are bilinearly upsampled to $544\times960$ before evaluation, so every method is scored on the same pixels.

We report two protocols.
\emph{Metric} scores predictions as output, without any scale correction.
\emph{Oracle} rescales each view by the median ratio between ground-truth and predicted depth, which isolates the shape of the prediction from its scale.
VGGT-$\Omega$ appears only in the oracle block: it predicts depth up to an unknown scale that varies across frames, so it has no meaningful metric result.
For DVGT-2, oracle scaling makes the result worse: on some frames it predicts near-zero depth over entire views, where the per-view median ratio is ill-defined and rescaling amplifies the error.

As shown in Tab.~\ref{tab:navsim_point}, our model is the most accurate under both protocols.
Even without any scale correction, it outperforms the oracle-scaled baselines, and its metric scale is nearly unbiased.

\begin{table*}[t]
\centering
\caption{\textbf{Per-pixel 3D point accuracy on NAVSIM navtest} (12,146 keyframes).
Best and second-best results in each block are shown in \textbf{bold} and \underline{underlined}; Bias is ranked by absolute value.}
\label{tab:navsim_point}
\small
\setlength{\tabcolsep}{5pt}
\fitwidth{%
\begin{tabular}{@{}llcccccc@{}}
\toprule
 & Method & EPE$_{3D}$ (m)$\downarrow$ & MAE (m)$\downarrow$ & Bias (m) & AbsRel$\downarrow$ & $\delta_{1.25}\uparrow$ & EPE$<$1\,m (\%)$\uparrow$ \\
\midrule
\multirow{4}{*}{\rotatebox{90}{Metric}}
 & VGGT-$\Omega$~\cite{vggtomega}  & -- & -- & -- & -- & -- & -- \\
 & DA3~\cite{da3}                  & \underline{3.76} & 3.52             & \underline{$-$0.12} & 0.212             & 0.752             & 38.0 \\
 & DVGT-2~\cite{dvgt2}             & 3.97             & \underline{3.22} & $-$1.27             & \underline{0.178} & \underline{0.831} & \underline{47.3} \\
 & \textbf{Ours}                   & \textbf{2.22} & \textbf{2.04} & \textbf{+0.01} & \textbf{0.125} & \textbf{0.890} & \textbf{65.5} \\
\midrule
\multirow{4}{*}{\rotatebox{90}{Oracle}}
 & VGGT-$\Omega$~\cite{vggtomega}  & \underline{2.67} & \underline{2.50} & $-$0.46             & \underline{0.145} & \underline{0.866} & \underline{59.1} \\
 & DA3~\cite{da3}                  & 3.19             & 2.99             & \underline{$-$0.37} & 0.168             & 0.818             & 53.2 \\
 & DVGT-2~\cite{dvgt2}             & 5.70             & 3.85             & $-$1.79             & 0.210             & 0.835             & 49.5 \\
 & \textbf{Ours}                   & \textbf{2.17} & \textbf{1.99} & \textbf{$-$0.01} & \textbf{0.121} & \textbf{0.892} & \textbf{67.3} \\
\bottomrule
\end{tabular}}
\end{table*}

\paragraph{nuScenes.} Tab.~\ref{tab:depth_vs_experts} evaluates depth on the nuScenes validation set, where our point targets are densified with VGGT-$\Omega$ pseudo-depth. Our planning model is more accurate than VGGT-$\Omega$ overall and in every distance range, even though VGGT-$\Omega$ is given a per-frame scale fitted to the ground-truth LiDAR. The learned geometry is therefore not limited by the model used to densify its targets.

\begin{table*}[t]
\centering
\small
\setlength{\tabcolsep}{5pt}
\caption{Depth accuracy on the nuScenes validation set (all frames,
six cameras, single-sweep LiDAR as ground truth, valid range $0$--$60$\,m).
Every row is scored on an identical pixel mask.
$^\dagger$VGGT-$\Omega$ predicts scale-ambiguous depth, so a single global scale
\emph{fitted to the ground-truth LiDAR} is applied per frame before scoring; its
numbers are therefore an upper bound and not obtainable at deployment. The other
two rows predict metric depth directly and use no ground truth at test time.}
\label{tab:depth_vs_experts}
\begin{tabular}{l cccc ccccc}
\toprule
\multirow{2}{*}{\textbf{Method}} & \multirow{2}{*}{\textbf{AbsRel} $\downarrow$} & \multirow{2}{*}{$\boldsymbol{\delta_{1}}$ $\uparrow$} & \multirow{2}{*}{\shortstack{\textbf{MAE}\\(m) $\downarrow$}} & \multirow{2}{*}{\shortstack{\textbf{EPE-3D}\\(m) $\downarrow$}} & \multicolumn{5}{c}{\textbf{AbsRel by distance} $\downarrow$} \\
\cmidrule(lr){6-10}
 & & & & & 0--10\,m & 10--20\,m & 20--30\,m & 30--40\,m & 40--60\,m \\
\midrule
DA3~\cite{da3} & 0.266 & 0.623 & 3.68 & 4.00 & 0.267 & 0.245 & 0.277 & 0.297 & 0.321 \\
VGGT-$\Omega$~\cite{vggtomega}$^\dagger$ & 0.188 & 0.825 & 2.55 & 2.76 & 0.194 & 0.160 & 0.197 & 0.210 & 0.228 \\
\rowcolor{gray!15}
\textbf{Ours} (planning model) & \textbf{0.173} & \textbf{0.828} & \textbf{2.36} & \textbf{2.56} & \textbf{0.178} & \textbf{0.147} & \textbf{0.183} & \textbf{0.200} & \textbf{0.216} \\
\bottomrule
\end{tabular}
\end{table*}

\section{Bench2Drive Multi-Ability Evaluation}
\label{sec:supp_b2d}
Tab.~\ref{tab:b2d_skill} breaks the closed-loop success rate down by the five driving skills of Bench2Drive. GeoAuto achieves the highest mean success rate. Compared with UniDriveVLA and VLGA, which share its backbone, it improves in merging and giving way, both of which require judging the gap to other agents.
\begin{table*}[t]
\centering
\caption{Per-skill closed-loop success rate (\%) on Bench2Drive.}
\label{tab:b2d_skill}
\begin{tabular}{lcccccc}
\toprule
Method & Merging & Overtaking & Emergency Brake & Give Way & Traffic Sign & Mean $\uparrow$ \\
\midrule
AD-MLP~\cite{admlp}                     & 0.00  & 0.00  & 0.00  & 0.00  & 4.35  & 0.87  \\
UniAD~\cite{uniad}                      & 14.10 & 17.78 & 21.67 & 10.00 & 14.21 & 15.55 \\
VAD~\cite{vad}                          & 8.11  & 24.44 & 18.64 & 20.00 & 19.15 & 18.07 \\
ThinkTwice~\cite{thinktwice}            & 13.72 & 22.93 & 52.99 & \textbf{50.00} & 47.78 & 37.48 \\
DriveAdapter~\cite{driveadapter}        & 14.55 & 22.61 & 54.04 & \textbf{50.00} & 50.45 & 38.33 \\
DriveTransformer~\cite{drivetransformer}& 17.57 & 35.00 & 48.36 & 40.00 & 52.10 & 38.60 \\
ReCogDrive~\cite{recogdrive}            & 29.73 & 20.00 & 69.09 & 20.00 & \textbf{71.34} & 42.03 \\
DriveMoE~\cite{drivemoe}                & 34.67 & 40.00 & 65.45 & 40.00 & 59.44 & 47.91 \\
ORION~\cite{orion}                      & 25.00 & 71.11 & \textbf{78.33} & 30.00 & 69.15 & 54.72 \\
UniDriveVLA~\cite{unidrivevla}          & 38.75 & \textbf{80.00} & 50.00 & 30.00 & 58.95 & 51.53 \\
VLGA~\citep{vlga}                      & 38.75 & 77.78 & 55.00 & 40.00 & 53.68 & 53.04 \\
\rowcolor{gray!10} \textbf{GeoAuto (Ours)} & \textbf{47.50} & 55.56 & 53.33 & \textbf{50.00} & 67.37 & \textbf{54.75} \\
\bottomrule
\end{tabular}
\end{table*}

\section{Qualitative Results}
\label{sec:supp_qual}

\begin{figure*}[t]
\centering
\includegraphics[width=\linewidth]{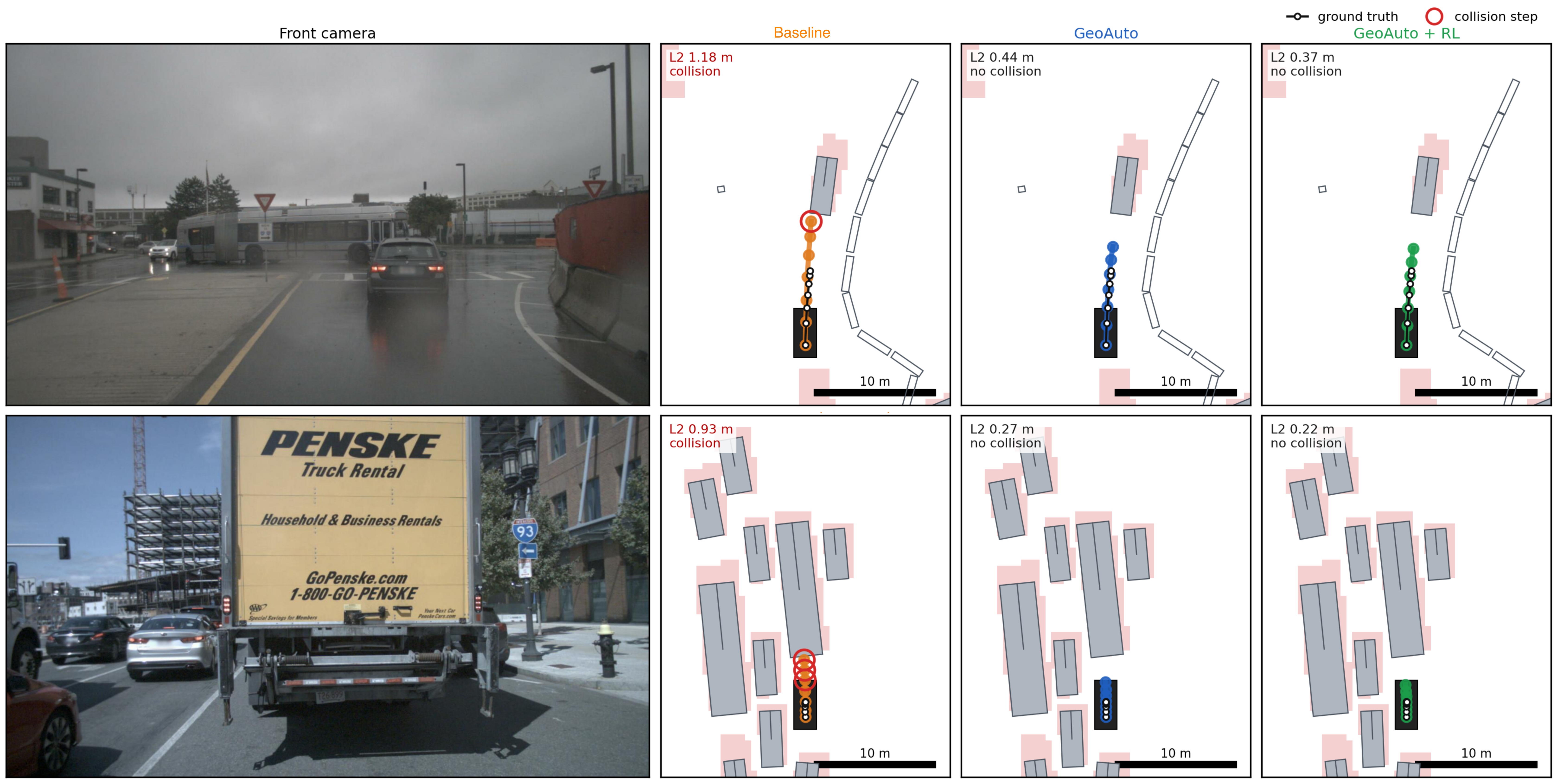}
\caption{\textbf{Open-loop planning on nuScenes without ego status.} Each row shows one validation frame: the front camera and the plans of three models from Tab.~\ref{tab:ablation_geom}, namely the baseline trained with the planning loss alone (row~1), the model with geometry supervision (w/ Geometry, row~4), and the same model after RL fine-tuning (w/ Geometry and RL, row~5). Gray: ground-truth boxes. Light red: the union of ground-truth vehicle occupancy over the six future steps. Black line with white dots: logged trajectory. Red circles: waypoints at which a collision is detected. Each panel gives the average L2 error of the plan and whether it collides. The two frames are among the four validation frames in which the baseline collides, neither model with geometry supervision collides, RL fine-tuning reduces the L2 error, and a vehicle is within 20\,m ahead.}
\label{fig:supp_nusc_qual}
\end{figure*}

\paragraph{nuScenes.} Fig.~\ref{fig:supp_nusc_qual} shows the effect of geometry supervision and RL fine-tuning in two frames where the ego vehicle follows another vehicle. In the first frame, the baseline plans a trajectory that is much longer than the logged one and runs into the vehicle ahead. In the second, the ego vehicle is nearly stationary behind a truck, and the baseline plans to move forward into it. With geometry supervision, the plan stops short of the leading vehicle in both frames, and RL fine-tuning further brings it closer to the logged trajectory.

\begin{figure*}[p]
\centering
\includegraphics[width=\linewidth,height=0.84\textheight,keepaspectratio]{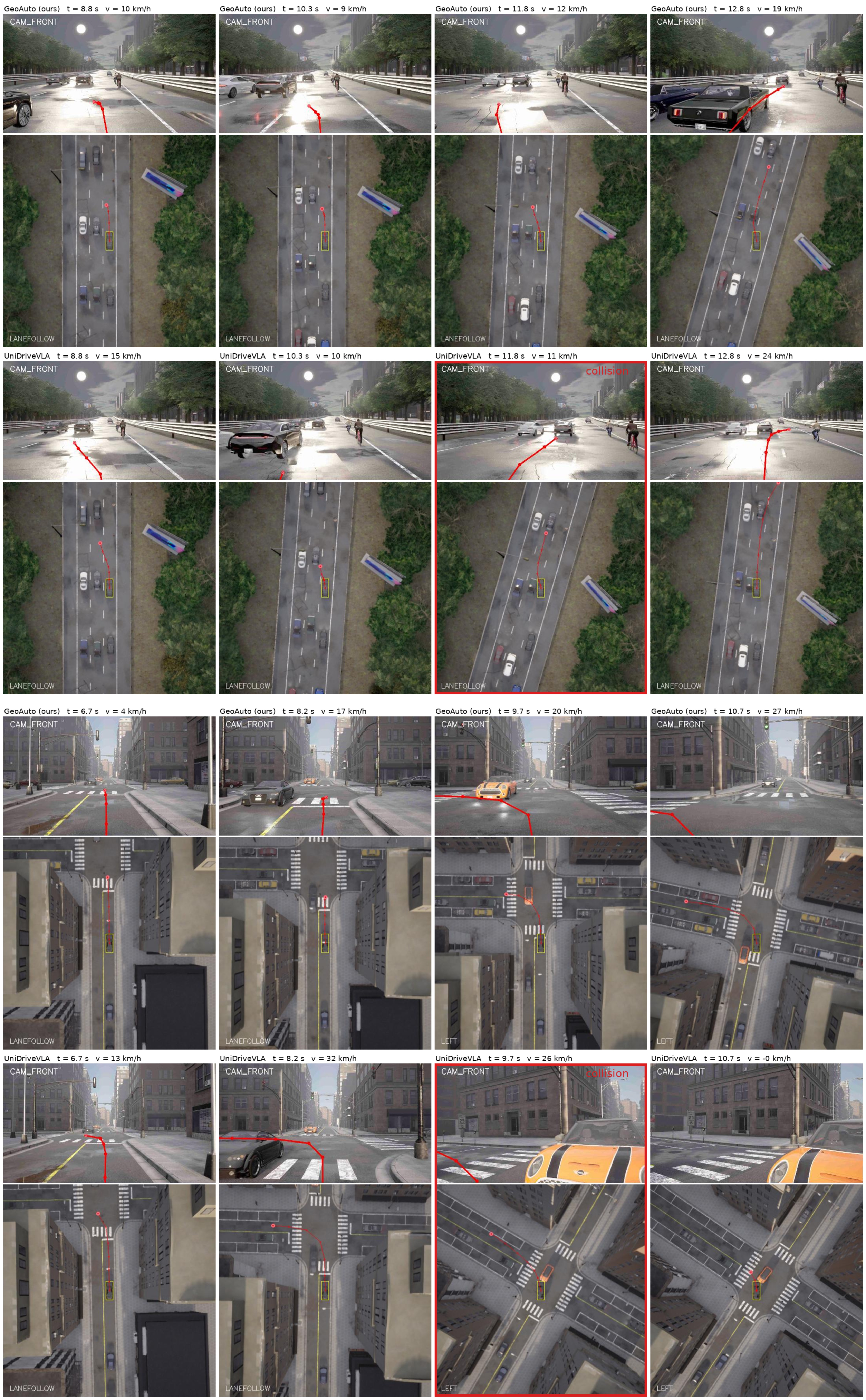}
\caption{\textbf{Closed-loop driving on Bench2Drive.} For each route, the upper row shows GeoAuto and the lower row UniDriveVLA at the same simulation times. Each panel shows the front camera and a bird's-eye view with the ego vehicle (yellow box) and the trajectory planned at that frame (red); the header gives the time and the ego speed, and the navigation command is shown at the bottom left. Red frames mark collisions.}
\label{fig:supp_b2d_qual}
\end{figure*}

\paragraph{Bench2Drive.} Fig.~\ref{fig:supp_b2d_qual} compares GeoAuto with UniDriveVLA on two closed-loop routes; UniDriveVLA is evaluated with its released Stage-3 checkpoint. On the first route, the ego vehicle approaches slow cyclists while vehicles pass in the adjacent lane. UniDriveVLA steers toward the adjacent lane and collides with a passing vehicle, whereas GeoAuto stays behind the cyclists and moves over only after the passing vehicles have gone by. On the second route, the ego vehicle turns left across oncoming traffic. UniDriveVLA approaches the junction at high speed and collides with an oncoming vehicle, whereas GeoAuto slows down before the junction and completes the turn.

\section{NAVSIM Evaluation}
\label{sec:supp_navsim}

On NAVSIM v1.1~\cite{navsim}, models are trained on navtrain and scored on the 12,146 navtest scenarios by the PDM score (PDMS), which aggregates no at-fault collision (NC), drivable-area compliance (DAC), ego progress (EP), time-to-collision (TTC), and comfort (Comf.). We use the same architecture and losses as on the other benchmarks, with point-map, occupancy, and scene-flow targets built from the NAVSIM LiDAR and boxes only (Sec.~\ref{sec:supp_targets}). We report the supervised model without reinforcement fine-tuning and compare it with methods trained without reinforcement learning. Results that select the best of several trajectories with the ground-truth score are not included.

Tab.~\ref{tab:navsim_pdms} reports the results, following the comparison of Qwen-Drive-1.0~\cite{zhou2026qwen}. GeoAuto does not generate reasoning text at inference, so the comparable setting of Qwen-Drive-1.0 is the one without reasoning. GeoAuto outperforms Qwen-Drive-1.0 both without and with reasoning, with the largest gain in drivable-area compliance. The same model also provides the per-pixel geometry evaluated in Sec.~\ref{sec:supp_geom}.

\begin{table*}[t]
\caption{Planning results on NAVSIM v1.1 \texttt{navtest}. All methods are trained without reinforcement learning and output one trajectory per scene, without best-of-$N$ selection. Results of other methods are taken from Qwen-Drive-1.0~\cite{zhou2026qwen}.}
\label{tab:navsim_pdms}
\centering
\small
\setlength{\tabcolsep}{6pt}
\fitwidth{%
\begin{tabular}{@{}lccccc>{\columncolor{gray!20}}c@{}}
\toprule
\textbf{Method} & \textbf{NC} $\uparrow$ & \textbf{DAC} $\uparrow$ & \textbf{EP} $\uparrow$ & \textbf{TTC} $\uparrow$ & \textbf{Comf.} $\uparrow$ & \textbf{PDMS} $\uparrow$ \\
\midrule
TransFuser~\cite{transfuser} & 97.7 & 92.8 & 79.2 & 92.8 & 100.0 & 84.0 \\
DRAMA~\cite{drama} & 98.0 & 93.1 & 80.1 & \textbf{94.8} & 100.0 & 85.5 \\
Hydra-MDP~\cite{hydramdp} & 98.3 & 96.0 & 78.7 & 94.6 & 100.0 & 86.5 \\
DiffusionDrive~\cite{diffusiondrive} & 98.2 & 96.2 & 82.2 & 94.7 & 100.0 & 88.1 \\
\midrule
Epona~\cite{epona} & 97.9 & 95.1 & 80.4 & 93.8 & 99.9 & 86.2 \\
ReCogDrive~\cite{recogdrive} & 98.3 & 95.1 & 81.1 & 94.3 & 100.0 & 86.8 \\
AutoVLA~\cite{autovla} & 96.9 & 92.4 & 75.8 & 88.1 & 99.9 & 80.5 \\
SpanVLA~\cite{spanvla} & 97.5 & 90.8 & 76.9 & 93.7 & 99.5 & 82.1 \\
\midrule
Qwen-Drive-1.0 w/o reasoning~\cite{zhou2026qwen} & 98.2 & 96.4 & 82.0 & 94.4 & 100.0 & 87.8 \\
Qwen-Drive-1.0 w/ reasoning~\cite{zhou2026qwen} & \textbf{98.4} & 96.6 & 82.4 & 94.7 & 100.0 & 88.2 \\
\midrule
\rowcolor{gray!10} \textbf{GeoAuto (Ours)} & 98.2 & \textbf{97.2} & \textbf{82.5} & \textbf{94.8} & 100.0 & \textbf{88.7} \\
\bottomrule
\end{tabular}}
\end{table*}

\end{document}